\documentclass{article}
\usepackage{iclr2027_conference,times}

\usepackage{amsmath,amsfonts,bm}

\def\eqref#1{equation~\ref{#1}}
\def\1{\bm{1}}

\DeclareMathAlphabet{\mathsfit}{\encodingdefault}{\sfdefault}{m}{sl}
\SetMathAlphabet{\mathsfit}{bold}{\encodingdefault}{\sfdefault}{bx}{n}

\usepackage[utf8]{inputenc}
\usepackage[T1]{fontenc}
\usepackage{hyperref}
\usepackage{url}
\usepackage{booktabs}
\usepackage{amsfonts}
\usepackage{nicefrac}
\usepackage{microtype}
\usepackage{graphicx}
\usepackage{wrapfig}
\usepackage{placeins}
\usepackage{xcolor}
\usepackage{amsmath}
\usepackage{enumitem}
\usepackage[ruled,vlined]{algorithm2e}

\newcommand{\ours}{CompWorld}
\newcommand{\oursfull}{Compositional Action Control}

\iclrfinalcopy

\title{CompWorld: \oursfull{} \\for Video World Models}

\author{Xuyuan Xiong$^{1,2}$\thanks{Work done during an internship at KlingAI Research.}\hspace{0.7em}Jiwen Yu$^{1}$\hspace{0.7em}Yao Lai$^{3}$\hspace{0.7em}Xintao Wang$^{2}$\hspace{0.7em}Pengfei Wan$^{2}$\hspace{0.7em}Xihui Liu$^{1}$\thanks{Corresponding author.} \\
$^{1}$The University of Hong Kong\hspace{1.0em}$^{2}$KlingAI Research\hspace{1.0em}$^{3}$University of Cambridge \\
\texttt{xiongxuyuan@connect.hku.hk}, \texttt{xihuiliu@hku.hk}
}

\begin{document}

\maketitle

\vspace{-3.0ex}
\noindent\begin{minipage}{\textwidth}
  \centering
  \makebox[\textwidth][c]{%
    \includegraphics[width=1.08\textwidth,trim=41bp 151bp 41bp 151bp,clip]{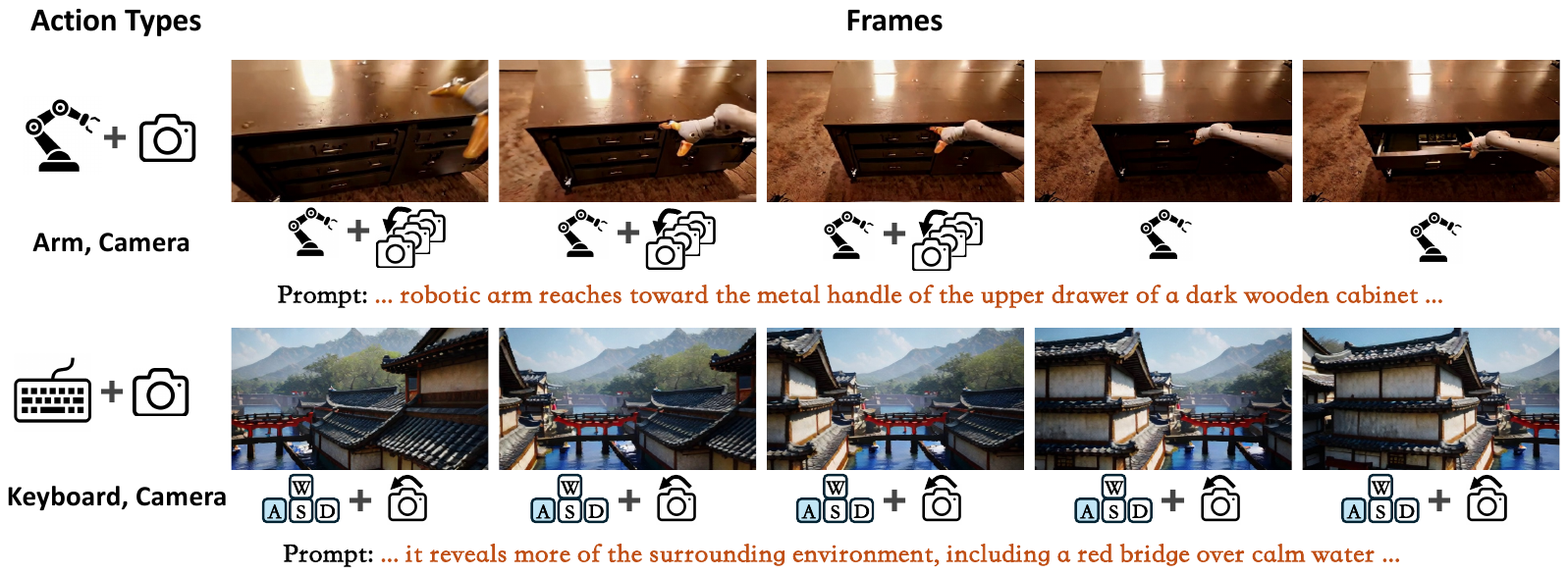}%
  }\par
  \vspace{-1.2ex}
  \makeatletter
  \def\@captype{figure}
  \makeatother
  \caption{\textbf{Compositional action control across heterogeneous action types.}
  Given a text prompt and multiple action streams, \ours{} conditions on
  heterogeneous controls such as arm motion with camera pose and keyboard movement
  with camera rotation, producing coherent videos whose dynamics reflect
  the combined effects of the specified actions.}
  \label{fig:method-overview}
  \vspace{0.8ex}
\end{minipage}\par

\vspace{-1.0ex}
\begin{abstract}
  Interactive video world models increasingly serve as controllable simulators for
  gaming, camera-controlled navigation, and robot manipulation, where generators
  must support heterogeneous actions such as keyboard commands, mouse motion,
  camera poses, and robot-arm trajectories. Yet existing models typically train
  action-specific modules in isolated representations that are difficult to
  combine without paired multi-action supervision. We introduce \ours{}, a
  framework that projects heterogeneous action streams into a text-aligned
  unified action space using the pretrained text space of a video generator as a
  shared interface prior, while retaining raw actions as precise inputs. Type-specific
  encoders map available controls to action tokens, learned ``not provided''
  placeholders fill absent slots, and Action-to-Text Fusion lets text tokens
  attend to action tokens before conditioning the generator through frozen
  Fused-Text Cross-Attention. We evaluate \ours{} on separate action-control
  subsets across an internal 1B model and Wan2.1-1.3B, and on two compositional
  benchmarks for keyboard plus camera pose and robot-arm plus camera pose, where
  neither action pair co-occurs in training. Across these settings, \ours{}
  improves compositional action following and video quality over FrameInject,
  TokenConcat, and GameFactory, while yielding a more semantically aligned
  conditioning interface.
\end{abstract}

\section{Introduction}
Recent video world models increasingly serve as controllable simulators for
interactive domains such as gaming, camera-controlled navigation, and
robot manipulation \citep{genie,gamefactory,irasim,adaworld,cosmos}. These applications require video generation models to support heterogeneous action control types.
For example, first-person gameplay combines WASD locomotion with simultaneous mouse view rotation in every frame, while tabletop robot manipulation coordinates an end-effector trajectory with an orbiting camera viewpoint. These scenarios require \textbf{compositional
action control} across heterogeneous action types for interactive video generation models (Fig.~\ref{fig:method-overview}).

\begin{figure*}[t]
  \centering
  \includegraphics[width=\textwidth,trim=41bp 84bp 41bp 83bp,clip]{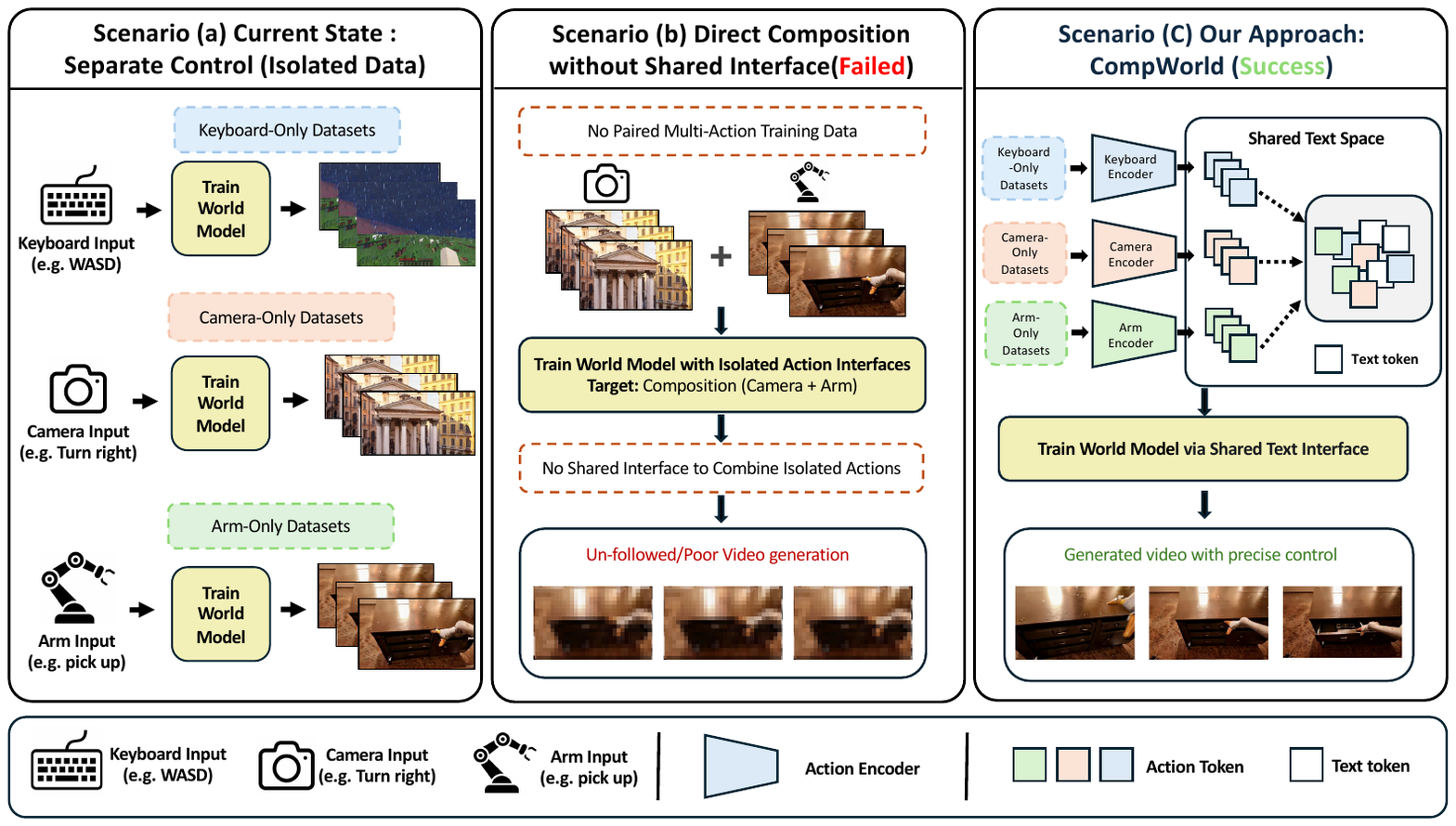}
  \vspace{-0.6ex}
  \caption{\textbf{Overview of our approach.}
(a) Existing datasets provide separate action annotations (e.g., keyboard, camera, arm), leading to separate action-control interfaces.
(b) Without a shared interface for isolated action representations, direct composition can yield unreliable joint control.
(c) Our method maps heterogeneous actions into a shared text-conditioned interface, enabling unified training across disjoint datasets and cross-action-type composition at inference.}
\label{fig:compare}
\end{figure*}

However, most existing video world models build and train action control modules only for a particular action type, such as camera or motion control \citep{cameractrl,motionctrl}, as shown in Fig.~\ref{fig:compare}(a).
Although these modules work well for their target action type, they represent different action types in isolated forms:
keyboard inputs as discrete embeddings, camera
poses as continuous pose vectors, and arm commands as trajectory vectors, \textit{etc}.
This isolation makes inference-time composition difficult: if action controls
are combined only after being learned in separate forms, one action stream may
dominate, another may be ignored, or the video may fail to follow the intended
joint command coherently (Fig.~\ref{fig:compare}(b)).
Since paired multi-action supervision is rarely available across heterogeneous control domains, the model needs a
shared interface for combining these isolated action representations.

We address this
problem with \ours{}, a video generation framework for \emph{\oursfull{}}.
The key idea is to use the pretrained text space of a text-conditioned video generation model as a shared interface prior for heterogeneous action representations, as shown in Fig.~\ref{fig:compare}(c).
This choice is
motivated by two complementary observations. On the one hand,
pretrained text embedding spaces offer such an interface: they encode semantic relations
among concepts such as moving, rotating, and grasping, and text-to-video
pretraining aligns this space with visual dynamics.
On the other hand, this does not mean replacing precise
action inputs with natural language prompts: language can describe actions at a
high level, but it cannot faithfully specify cursor displacements, camera
rotations, or end-effector trajectories.
\ours{} therefore keeps the original
action streams as precise inputs, while projecting them into a text-aligned
unified action space that provides a pretrained semantic prior for conditioning
the video generation model.

Concretely, \ours{} uses action type-specific encoders to convert raw action inputs such as
keyboard, mouse, camera-pose, and robot-arm sequences into action tokens with the
same dimensionality as text tokens.
Since a training video
usually contains only a subset of the supported action
types, \ours{} keeps a fixed action slot
for each supported action type and fills unavailable action types with a learned
``not provided'' placeholder. This placeholder explicitly represents the absence
of an action type, so videos paired with different action types can still be
trained under the same text-aligned unified action space.
Action-to-Text Fusion then enables text tokens to attend to
action tokens.
The resulting
fused text tokens replace the original text tokens and condition the
video generation model through Fused-Text Cross-Attention. In this way, each
action type learns how to modify the same pretrained
text space, while multiple available action types can be fused jointly at
inference time to produce compositional action control.

Our work makes three main contributions:
\begin{enumerate}[leftmargin=*]
    \item While most previous works condition video world models on a single action type or rely on jointly annotated multi-action recordings, we study compositional action control learned from separate action-annotated datasets, where heterogeneous action controls are combined at inference without paired training supervision for the composed pair.
    \item We propose \ours{}, a framework that projects heterogeneous action streams into a text-aligned action space, using action
    type-specific encoders, learned ``not provided'' placeholders, and
    Action-to-Text Fusion to condition video generation through the pretrained text space.
    \item We conduct experiments across keyboard, mouse, camera-pose, and
    robot-arm controls, including two compositional benchmarks on keyboard plus camera pose and robot-arm plus camera pose that combine heterogeneous controls at inference without paired multi-action training data, and show that the design transfers to the open Wan2.1-1.3B model. \ours{} follows heterogeneous controls better than FrameInject, TokenConcat, and GameFactory, with a more semantically aligned interface than FrameInject and TokenConcat.
\end{enumerate}

\section{Related Work}

\paragraph{Action Control in Video World Models.}
World models learn predictive dynamics for sequential decision making
\citep{worldmodel,dreamerv2}, and video world models increasingly serve as
controllable simulators for driving, gaming, and robotics
\citep{drivegan,gaia-1,vista,genie,gamefactory,irasim,robodreamer,adaworld,cosmos}.
Game and navigation world models respond to keyboard, mouse, and viewpoint actions
\citep{oasis2024,diamond,genie2,matrixgame,worldplay,lingbotworld}, and Hunyuan-GameCraft
\citep{gamecraft} unifies keyboard and mouse into a shared camera representation; these
systems train on gameplay or navigation trajectories in which the control signals co-occur. Other
methods condition generation on camera trajectories
\citep{cameractrl,direct-a-video,syncammaster}, motion cues
\citep{motionctrl,guo2025sparsectrl,3dtrajmaster}, or physics-based interactions
\citep{motioncraft,physdreamer,physgen}, each through a module for one action
type. Since action-annotated datasets usually cover a single action domain or
interaction setting \citep{minerl,bridge,nuscenes,gamefactory}, paired
supervision across heterogeneous domains (such as robot manipulation and moving cameras) is rare, and these
designs do not directly address how heterogeneous controls should be combined without paired multi-action annotations. UniSim \citep{unisim}
also learns from datasets covering different aspects of interaction; we
specifically focus on simultaneously composing heterogeneous action streams whose pairings never appear together in training.

\paragraph{Composing Heterogeneous Conditions.}
Controllable diffusion models combine heterogeneous conditions in two ways.
Some train one model on conditions derived from the same sample
\citep{composer,unicontrolnet,videocomposer}, which presumes jointly annotated
data; others combine separately trained modules or conditional scores at
inference \citep{controlnet,t2iadapter,composablediffusion}, which leaves the
interaction between conditions unlearned (Fig.~\ref{fig:compare}(b)).
\ours{} lies between the two: each action type is learned from its own
dataset, yet all of them modify the same pretrained text space, which mediates
their composition.

\paragraph{Pretrained Text Space for Action Representations.}
Text-conditioned video generation has advanced from early transformer and
diffusion models
\citep{hong2022cogvideo,imagen,blattmann2023stable,chen2024videocrafter2,kondratyuk2023videopoet}
to recent large-scale foundation models
\citep{vidu,hunyuanvideo,moviegen,wan,seaweed,veo2,mao2025yume}. Related
multimodal generation and embodied AI studies further show that language and
text-aligned representations can support semantic abstraction and compositional
generalization \citep{magvitv2,emu3,nova,zhou2024transfusion,vima,rt-2,unipi}.
Robot learning, in turn, handles heterogeneous action spaces with shared
transformer policies across embodiments \citep{octo,hpt,crossformer} or with
latent actions learned from unlabeled video \citep{genie,adaworld,lapa}, whereas
\ours{} anchors explicit action streams to a pretrained text space. It still
keeps actions as precise inputs rather than prompts, since language alone
cannot faithfully specify cursor displacements, camera rotations, or
end-effector trajectories.

\section{Method}

\ours{} is designed to learn compositional action control when paired multi-action supervision is unavailable for target action combinations.
Instead of combining isolated action-control modules only at inference time, \ours{} maps heterogeneous action streams into a text-aligned action space and lets them modify the pretrained text space before the video generation model consumes the condition.
This keeps raw actions as precise inputs, while using the pretrained text space as a shared interface prior for different action types.
In other words, \ours{} does not learn an unstructured action space from scratch; it learns how each action type should enter a text space already aligned with video dynamics.

We first summarize the text-to-video backbone in
Sec.~\ref{sec:preliminaries}. We then describe how \ours{} represents available
and unavailable action types with fixed action slots in
Sec.~\ref{sec:action_tokens}, and how Action-to-Text Fusion turns these action
tokens into fused text tokens in Sec.~\ref{sec:action_to_text_fusion}.

\subsection{Preliminaries}
\label{sec:preliminaries}

\begin{wrapfigure}[20]{r}{0.50\columnwidth}
  \vspace{-3ex}
  \centering
  \includegraphics[width=\linewidth,trim=41bp 94bp 41bp 83bp,clip]{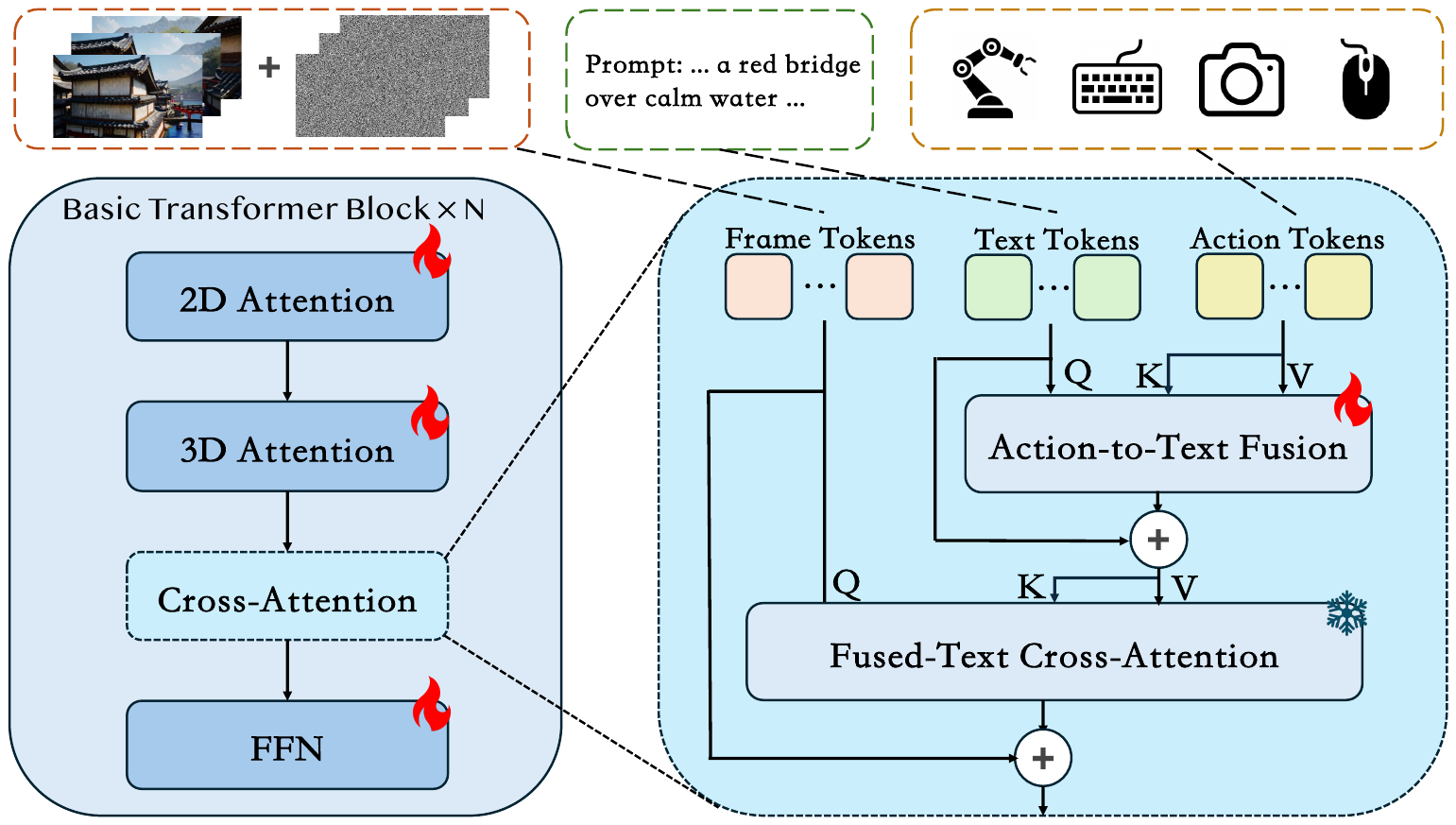}
  \vspace{-1.4ex}
  \caption{Overview of the model architecture. Left: the pretrained video
  backbone with 2D attention, 3D attention, cross-attention, and FFN blocks.
  Right: action tokens are first fused into text tokens by
  \textbf{Action-to-Text Fusion}; the resulting fused text features then
  condition frame tokens through \textbf{Fused-Text Cross-Attention}.}
  \label{fig:model-architecture}
  \vspace{-1.4ex}
\end{wrapfigure}

\paragraph{Text-to-Video Model.}
Our backbone is a full-sequence latent text-to-video diffusion model
(Fig.~\ref{fig:model-architecture}):
a causal 3D VAE followed by a Diffusion
Transformer (DiT) whose blocks contain 2D attention, 3D attention,
cross-attention, and FFN modules \citep{he2022latent,dit}. Given a video
\(\mathbf{X}=\{x^0,x^1,\ldots,x^{nr}\}\), the VAE encoder produces latent video
tokens \(\mathbf{Z}_0=\mathcal{E}_v(\mathbf{X})=\{z^0,z^1,\ldots,z^n\}\),
where the temporal compression factor \(r\) maps \(1+nr\) frames to \(1+n\)
latent steps. A text encoder maps the prompt \(c\) to \(L\) text tokens
\(\mathbf{Y}=\mathcal{E}_{\text{text}}(c)\in\mathbb{R}^{L\times d}\), where
\(d\) is the hidden dimension. During
diffusion training, noise \(\epsilon\) is added to obtain \(\mathbf{Z}_t\), and
the denoiser predicts the noise conditioned on text tokens:
\[
\mathcal{L}_{\text{t2v}} =
\mathbb{E}
\left[
\left\|
\epsilon_{\theta}(\mathbf{Z}_{t}, t, \mathbf{Y}) - \epsilon
\right\|_2^2
\right].
\]
Here \(t\) denotes the diffusion denoising timestep, which is distinct from
the latent video timestep index \(\tau\) used below.
In the pretrained backbone, text tokens are injected into visual tokens through
text-video cross-attention. In \ours{}, we apply this inherited layer to fused
text tokens and refer to it as \textbf{Fused-Text Cross-Attention}.

\subsection{Action Tokens with Not-Provided Placeholders}
\label{sec:action_tokens}

Let \(\mathcal{M}\) denote the set of supported action types, including keyboard,
mouse, camera-pose, and robot-arm actions. For each supported action type
\(m\), an action type-specific encoder \(\mathcal{E}_{a,m}\) maps
the raw action stream \(\mathbf{A}_m\) into action tokens
\(\mathbf{U}_m\in\mathbb{R}^{(n+1)\times w\times d}\), where \(w\) is the local
action-window length aligned to each latent timestep. Raw actions are grouped according to the latent video timesteps following the sliding-window design of GameFactory
\citep{gamefactory}, so each latent timestep attends to its corresponding window of \(w\) action
tokens.
Discrete keyboard and button states are represented as multi-hot vectors and projected into
action tokens, while continuous mouse displacements, camera extrinsics, and robot-arm trajectories
are encoded from their raw action vectors by their respective encoders.

Different training videos may annotate different subsets of the supported
action types. To keep the input format fixed, \ours{} assigns one action slot
to each supported action type and keeps the slot order unchanged for all
training and inference examples. If an action type is available, its slot is
filled with encoded action tokens; otherwise, it holds a learned
``not provided'' placeholder:
\[
\mathbf{U}_m =
\begin{cases}
\mathcal{E}_{a,m}(\mathbf{A}_m), & \text{if action type } m \text{ is provided}, \\
\operatorname{Repeat}(\mathbf{u}^{\text{miss}}_m,n+1,w), &
\text{otherwise}.
\end{cases}
\]
The placeholder explicitly represents the absence of an action type.
With this completed slot structure, videos annotated with
different action types can train the same text-aligned action space.
At inference, the same fixed slots can contain any
available subset of action types, including multiple action streams that were
not paired together in the training annotations.

\subsection{Action-to-Text Fusion}
\label{sec:action_to_text_fusion}

After filling the action slots, \ours{} concatenates the action tokens from all
supported action types at each latent timestep in a fixed slot order:
\[
\mathbf{U}_{\tau}=\operatorname{Concat}_{m\in\mathcal{M}}(\mathbf{U}_{m,\tau})
\in \mathbb{R}^{|\mathcal{M}|w\times d},
\]
where \(\tau \in \{0,\ldots,n\}\) indexes the latent video timestep. We write
\(\mathbf{U}=\{\mathbf{U}_{\tau}\}_{\tau=0}^{n}\) for the temporally ordered
action-token collection. \ours{} then fuses each \(\mathbf{U}_{\tau}\) into the
pretrained text space. In the \(\ell\)-th DiT block, Action-to-Text Fusion lets text tokens
attend to the action tokens at the corresponding latent timestep. Text tokens
serve as queries and action tokens as keys and values:
\[
\mathbf{Y}_{\tau}^{\text{fuse},(\ell)} =
\mathrm{CrossAttn}_{\text{A2T}}^{(\ell)}(\mathbf{Y}, \mathbf{U}_{\tau}, \mathbf{U}_{\tau})
+ \mathbf{Y}.
\]
Stacking over latent timesteps gives
\(\mathbf{Y}^{\text{fuse},(\ell)}\in\mathbb{R}^{(n+1)\times L\times d}\), so
each latent timestep receives a different fused text condition.
The residual connection preserves the pretrained text representation, while the attention output adds continuous, timestep-specific offsets from the provided action streams.
Because text tokens attend to action tokens, actions modify the text condition before it is used by the video generation model, rather than being injected as a separate control branch.
The condition therefore remains text-like, while encoding precise keyboard, mouse, camera-pose, or robot-arm controls.

Fused-Text Cross-Attention then uses the fused text tokens in place of the
original text tokens at the corresponding latent timestep. Let
\(\mathbf{H}_{\tau}^{(\ell)}\) denote the visual tokens at latent timestep \(\tau\) in DiT block \(\ell\):
\[
\mathbf{H}_{\text{out},\tau}^{(\ell)} =
\mathrm{CrossAttn}_{\text{FTC}}^{(\ell)}(
\mathbf{H}_{\tau}^{(\ell)},
\mathbf{Y}_{\tau}^{\text{fuse},(\ell)},
\mathbf{Y}_{\tau}^{\text{fuse},(\ell)}).
\]
Visual tokens are thus conditioned through the pretrained text-space
interface, and because every action type modifies the same text space, several
action types can be fused jointly at inference. To preserve this interface
during action-conditioned training, we keep the Fused-Text Cross-Attention
weights fixed; the action type-specific encoders, learned ``not provided''
placeholders, Action-to-Text Fusion layers, and the remaining backbone blocks
are trainable.

\paragraph{Baseline Injection Strategies.}
For comparison, we consider two common ways to inject the same action
tokens. FrameInject adds action tokens to visual tokens before
the backbone 3D attention,
\[
\tilde{\mathbf{H}}_{\tau}^{(\ell)} =
\mathbf{H}_{\tau}^{(\ell)} + P(\mathbf{U}_{\tau}),
\]
where \(P\) projects the action tokens at the corresponding latent
timestep into the visual stream. TokenConcat concatenates text and action
tokens at each latent timestep before cross-attention,
\[
\mathbf{C}_{\text{concat},\tau} = [\mathbf{Y}; \mathbf{U}_{\tau}].
\]
\ours{} differs from both by first fusing action tokens into text tokens, so
the video generation model is still conditioned through Fused-Text
Cross-Attention. Appendix~\ref{app:implementation_details} provides the
action-encoder and FrameInject broadcasting details. For these baselines, the
inherited backbone, including the same cross-attention layer, is trained
together with the added action-injection modules.

\section{Experiments}

\subsection{Experimental Settings}
\label{sec:exp_settings}

\paragraph{Compared Methods.}
We compare \ours{} with the controlled injection baselines FrameInject and
TokenConcat (Sec.~\ref{sec:action_to_text_fusion}), which share its backbone
and action tokens (including the not-provided placeholders) and instantiate
additive visual-stream injection \citep{cameractrl,motionctrl} and attention
token concatenation, respectively. We additionally compare with
GameFactory~\citep{gamefactory}, a published action-conditioned video generator
reimplemented on the same data and backbone following its original design
(discrete actions via cross-attention, continuous actions via channel-wise
visual concatenation).

\begin{figure*}[!t]
\centering
\includegraphics[width=0.72\textwidth,trim=41bp 84bp 41bp 83bp,clip]{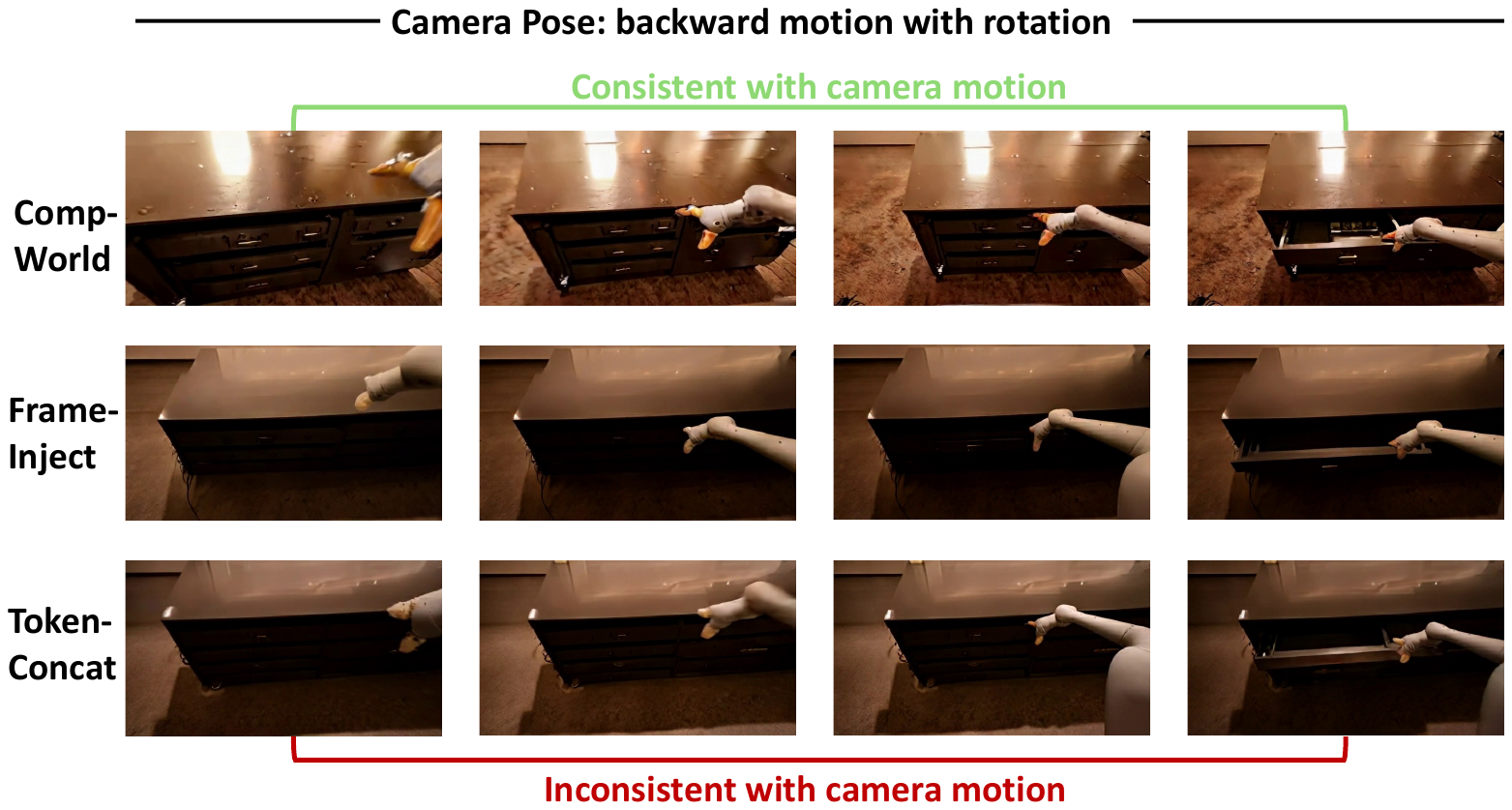}
\vspace{-0.6ex}
\caption{Qualitative compositional action control. In this RT-1-style arm+camera
example, \ours{} follows the commanded backward camera rotation alongside the
arm motion after training on separate action-type annotations, whereas
FrameInject and TokenConcat fail to execute the intended camera trajectory coherently.}
\label{fig:cross_type_generalization}
\end{figure*}

\paragraph{Implementation Details.}
Our main experiments are implemented on an internal 1B-parameter pre-trained
text-to-video Diffusion Transformer (Sec.~\ref{sec:preliminaries}); to verify
backbone transfer on an open-weight generator, we also evaluate on
Wan2.1-1.3B \citep{wan} (Table~\ref{tab:wan_subset_results}, with settings in
Appendix~\ref{app:implementation_details}). On the 1B backbone, videos are
generated at \(640 \times 352\) resolution with 77 frames, except RT-1 at its
native \(320 \times 256\) resolution. The causal 3D VAE uses a temporal
compression ratio of 4, mapping each 77-frame clip to 20 latent timesteps with
no extra context history. Models are trained on 8 NVIDIA A100 GPUs (batch size
64 for 10{,}000 iterations on the 1B multi-subset benchmark). During sampling,
we apply text classifier-free guidance \citep{cfg} with 50 sampling steps under
matched backbones and data splits.

\paragraph{Evaluation Metrics.}
We evaluate all methods on held-out test clips. To measure camera adherence, we
reconstruct relative camera trajectories with GLOMAP \citep{pan2024glomap} and
define Cam as the trajectory error against the ground-truth video (or against
the commanded camera poses when no ground-truth joint video exists) on
scale-normalized relative camera matrices; lower is better. RT-1 per-subset
omits Cam because its recorded camera is static. We also report PSNR and LPIPS
on paired frames for reconstruction fidelity, and FID \citep{heusel2017gans}
and FVD \citep{unterthiner2018towards} for visual and temporal quality. On
arm+camera, where no paired ground-truth video exists, we further decompose Cam
into rotation error (RotErr) and scale-normalized translation error (TransErr),
and track 2D end-effector trajectory error (EE-TrajErr) using CoTracker
\citep{karaev2024cotracker}.

\subsection{Compositional Action Control Generalization}
\label{sec:cross_type_control_generalization}

\begin{figure*}[t]
\centering
\includegraphics[width=0.81\textwidth,trim=41bp 84bp 41bp 83bp,clip]{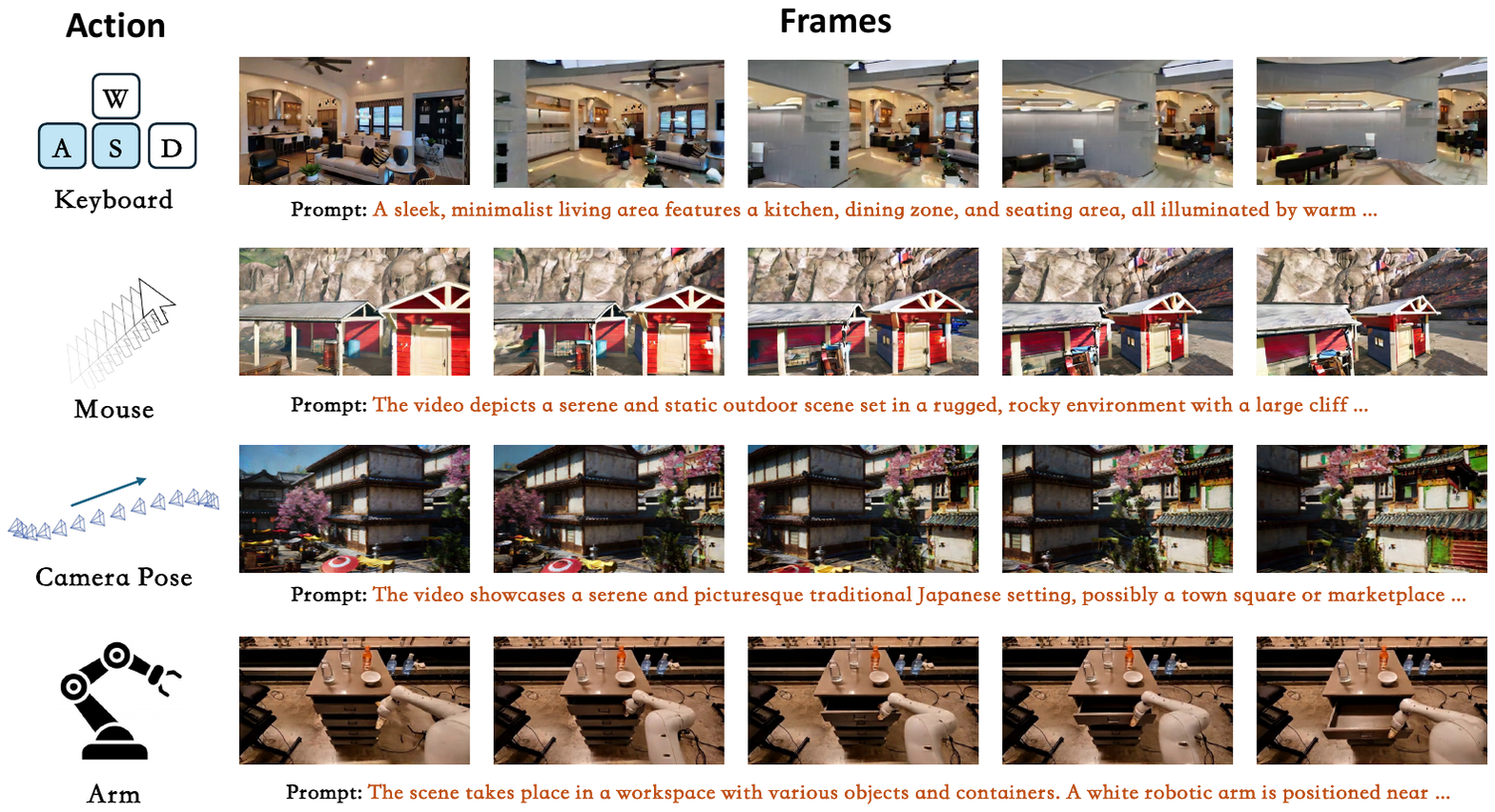}
\vspace{-0.6ex}
\caption{Qualitative results under separate action-control settings with
\ours{}.}
\label{fig:single_modality_control}
\end{figure*}

\paragraph{Keyboard + camera pose composition.}
This setting directly tests compositional action control: keyboard and
camera-pose controls must work together at inference, while paired
keyboard-camera annotations are unavailable during training.
We construct a cross-source benchmark that trains on two separate sources:
GF-Keyboard from GameFactory/GF-Minecraft \citep{gamefactory} for keyboard
control, and Context-as-Memory \citep{yu2025context} for camera poses.
At evaluation, we use held-out GF-Keyboard+Mouse clips and convert mouse
viewpoint rotations into camera-pose inputs, producing paired keyboard and
camera-pose commands that never co-occur in training while retaining recorded
joint-action videos as ground truth for paired evaluation. The protocol stresses
cross-source composition: the camera branch is trained on Context-as-Memory
poses but evaluated on converted viewpoint rotations in GF-Minecraft, while the
keyboard branch stays in-domain.

\begin{wraptable}[11]{r}{0.5\columnwidth}
  \vspace{-3.6ex}
  \centering
  \caption{Compositional action control without paired keyboard-camera
  annotations.}
  \label{tab:cross_type_generalization}
  \scriptsize
  \setlength{\tabcolsep}{2.2pt}
  \resizebox{\linewidth}{!}{
  \begin{tabular}{lccccc}
  \toprule
  Method & Cam$\downarrow$ & PSNR$\uparrow$ & LPIPS$\downarrow$ & FID$\downarrow$ & FVD$\downarrow$ \\
  \midrule
  FrameInject & 28.07 & 15.54 & 0.6307 & 91.48 & 843.31 \\
  TokenConcat & 27.91 & 15.72 & 0.6237 & 89.66 & 730.16 \\
  GameFactory & 31.08 & 15.96 & 0.6132 & 87.75 & \textbf{686.56} \\
  \midrule
  \ours{} & \textbf{26.99} & \textbf{16.62} & \textbf{0.6074} & \textbf{84.74} & 781.96 \\
  \ours{} w/o Fix & 27.63 & 15.64 & 0.6290 & 91.82 & 720.84 \\
  \ours{} w/o Placeholder & 28.85 & 16.22 & 0.6105 & 91.42 & 804.63 \\
  \ours{} w/o Text-Align & 29.60 & 15.96 & 0.6169 & 98.35 & 838.36 \\
  \bottomrule
  \end{tabular}
  }
  \vspace{-1.2ex}
\end{wraptable}

Table~\ref{tab:cross_type_generalization} reports the benchmark: \ours{} attains
the best Cam, PSNR, LPIPS, and FID, outperforming FrameInject, TokenConcat, and
GameFactory on control adherence, paired fidelity, and image quality.
Its FVD is higher than those of TokenConcat and GameFactory, which both follow
the joint command less closely (higher Cam). Because FVD compares video
distributions without reference to the command, it does not penalize such
control deviations: GameFactory reaches the lowest FVD despite the highest
camera error (31.08). Similarly, the w/o Fix variant obtains a lower FVD but
worse Cam, paired metrics, and FID, trading control adherence for temporal
smoothness (Sec.~\ref{sec:ablation_study}).

\paragraph{Robot-arm + camera pose composition.}
This setting tests compositional control across two distinct action domains:
robot-arm and camera-pose controls must compose at inference, while no paired
arm-camera training data is available. Training learns camera control from
SpatialVID and arm control from RT-1 (alongside P2P gameplay, with absent slots
filled by ``not provided'' placeholders). At evaluation, we construct 300 clips
per method from 50 held-out RT-1 test clips and 6 commanded camera trajectories
(5 moving trajectories and 1 static), conditioned on the scene context, recorded
arm actions, commanded camera poses, and a text prompt describing only the RT-1
scene and manipulation. Since no ground-truth joint video exists, each stream is
evaluated against its own reference: Cam, RotErr, and TransErr are measured
against the commanded camera trajectory over clips registered by GLOMAP across
compared methods, while EE-TrajErr measures the 2D gripper trajectory distance
(normalized by the image diagonal) tracked with CoTracker
\citep{karaev2024cotracker} against the recorded RT-1 episode after background
stabilization.

\begin{table}[!t]
  \centering
  \caption{Robot-arm plus camera-pose compositional control on RT-1 scenes
  with commanded camera trajectories.}
  \label{tab:arm_camera_generalization}
  \small
  \setlength{\tabcolsep}{5pt}
  \begin{tabular}{lcccccc}
  \toprule
  Method & EE-TrajErr (\%)$\downarrow$ & RotErr$\downarrow$ & TransErr$\downarrow$ & Cam$\downarrow$ & FID$\downarrow$ & FVD$\downarrow$ \\
  \midrule
  FrameInject & 25.4 & 1.403 & 10.016 & 10.469 & 80.15 & 754.31 \\
  TokenConcat & 24.6 & 1.336 & 11.904 & 12.351 & 74.21 & 745.32 \\
  GameFactory & 24.0 & 1.225 & 12.936 & 13.249 & 75.74 & 708.90 \\
  \midrule
  \ours{} & \textbf{19.6} & \textbf{1.150} & \textbf{9.601} & \textbf{9.940} & \textbf{74.08} & \textbf{660.10} \\
  \ours{} w/o Text-Align & 24.4 & 1.635 & 13.517 & 14.023 & 74.57 & 666.52 \\
  \bottomrule
  \end{tabular}
  \vspace{-0.8ex}
\end{table}

Table~\ref{tab:arm_camera_generalization} shows that \ours{} achieves the lowest
error on both control streams (19.6\% EE-TrajErr and 9.940 Cam) as well as the
lowest FID and FVD (Fig.~\ref{fig:cross_type_generalization}). While FrameInject
attains a comparable camera trajectory score (10.469 Cam), its arm tracking
error remains substantially higher (25.4\% vs.\ 19.6\% EE-TrajErr), indicating
that \ours{} better coordinates simultaneous arm and camera control. Appendix~\ref{app:held_out_combinations} further evaluates held-out joint
keyboard commands within a single action type, where \ours{} likewise
outperforms FrameInject and TokenConcat.

\subsection{Comparison Results}
\label{sec:compare_results}

\paragraph{Datasets.}
We evaluate on three action-control subsets: P2P \citep{yue2026scaling}
(keyboard-and-mouse), SpatialVID \citep{wang2025spatialvid} (camera pose),
and RT-1 \citep{rt-1} (robot arm). We use 8 P2P games for consistent action
semantics, resize P2P and SpatialVID to \(640\times 352\) and keep RT-1 at
\(320\times 256\), segment each source into fixed-length clips, and hold out
5\% for testing.
Together, these sources test whether one shared interface can be learned from
videos annotated with different action types across domains. We report full
per-subset results on the internal 1B backbone
(Table~\ref{tab:subset_compare_results}) and Wan2.1-1.3B
(Table~\ref{tab:wan_subset_results}), with qualitative examples in
Fig.~\ref{fig:single_modality_control};
Appendix~\ref{app:overall_results} summarizes the merged evaluation over the
three subsets on both backbones.

\paragraph{Quantitative Analysis.}
Beyond the compositional benchmarks, the per-subset results test whether
\ours{} serves as a shared action-conditioning interface across
heterogeneous action types. On the internal 1B backbone
(Table~\ref{tab:subset_compare_results}), \ours{} attains the best value on
every metric across P2P, SpatialVID, and RT-1, beating FrameInject,
TokenConcat, and GameFactory. The same interface transfers to
Wan2.1-1.3B \citep{wan} (Table~\ref{tab:wan_subset_results}), where \ours{}
again leads on most metrics across the three subsets, indicating that the
text-aligned design is not tied to one video generator. On both backbones, the
merged summary in Appendix~\ref{app:overall_results} shows \ours{} achieving
the best value on all five aggregate metrics, from camera following (Cam) to
video quality (FVD).

\begin{table*}[!ht]
\centering
\caption{Internal 1B per-subset evaluation on P2P, SpatialVID, and RT-1.}
\label{tab:subset_compare_results}
\scriptsize
\setlength{\tabcolsep}{4pt}
\resizebox{\textwidth}{!}{
\begin{tabular}{lcccccccccccccc}
\toprule
Method & \multicolumn{5}{c}{P2P (Keyboard+Mouse)} & \multicolumn{5}{c}{SpatialVID (Camera Pose)} & \multicolumn{4}{c}{RT-1 (Arm)} \\
\cmidrule(lr){2-6} \cmidrule(lr){7-11} \cmidrule(lr){12-15}
& Cam$\downarrow$ & PSNR$\uparrow$ & LPIPS$\downarrow$ & FID$\downarrow$ & FVD$\downarrow$
& Cam$\downarrow$ & PSNR$\uparrow$ & LPIPS$\downarrow$ & FID$\downarrow$ & FVD$\downarrow$
& PSNR$\uparrow$ & LPIPS$\downarrow$ & FID$\downarrow$ & FVD$\downarrow$ \\
\midrule
FrameInject & 17.74 & 12.09 & 0.5280 & 74.36 & 1047.40 & 18.94 & 11.34 & 0.6155 & 87.12 & 1108.42 & 17.27 & 0.3233 & 60.34 & 684.54 \\
TokenConcat & 15.01 & 12.96 & 0.5143 & 69.50 & 936.77 & 8.30 & 13.66 & 0.5196 & 56.01 & 639.24  & 18.58 & 0.2889 & 54.88 & 553.80 \\
GameFactory & 15.43 & 13.45 & 0.5090 & 75.22 & 1064.80 & 10.34 & 12.91 & 0.5270 & 62.84 & 768.70 & 18.44 & 0.3020 & 56.06 & 560.30 \\
\midrule
\ours{} & \textbf{14.26} & \textbf{13.46} & \textbf{0.5086} & \textbf{63.77} & \textbf{935.85} & \textbf{6.17} & \textbf{15.26} & \textbf{0.4564} & \textbf{54.93} & \textbf{576.28} & \textbf{19.55} & \textbf{0.2687} & \textbf{52.45} & \textbf{481.05} \\
\ours{} w/o Fix & 14.35 & 12.07 & 0.5266 & 73.87 & 1054.95 & 7.22 & 13.45 & 0.5127 & 73.83 & 899.14 & 19.11 & 0.2824 & 56.97 & 601.18 \\
\bottomrule
\end{tabular}
}
\vspace{-0.8ex}
\end{table*}

\begin{table*}[!ht]
\centering
\caption{Wan2.1-1.3B per-subset evaluation on P2P, SpatialVID, and RT-1.}
\label{tab:wan_subset_results}
\scriptsize
\setlength{\tabcolsep}{4pt}
\resizebox{\textwidth}{!}{
\begin{tabular}{lcccccccccccccc}
\toprule
Method & \multicolumn{5}{c}{P2P (Keyboard+Mouse)} & \multicolumn{5}{c}{SpatialVID (Camera Pose)} & \multicolumn{4}{c}{RT-1 (Arm)} \\
\cmidrule(lr){2-6} \cmidrule(lr){7-11} \cmidrule(lr){12-15}
& Cam$\downarrow$ & PSNR$\uparrow$ & LPIPS$\downarrow$ & FID$\downarrow$ & FVD$\downarrow$
& Cam$\downarrow$ & PSNR$\uparrow$ & LPIPS$\downarrow$ & FID$\downarrow$ & FVD$\downarrow$
& PSNR$\uparrow$ & LPIPS$\downarrow$ & FID$\downarrow$ & FVD$\downarrow$ \\
\midrule
FrameInject & 16.14 & 10.82 & 0.6348 & 109.74 & 1496.54 & 13.13 & 10.86 & 0.6186 & 86.30 & 1000.70 & 12.61 & 0.4046 & 84.62 & 1143.68 \\
TokenConcat & 15.11 & 11.24 & 0.5658 & 89.18 & 1314.09 & 13.28 & 11.40 & 0.5831 & 67.56 & 954.82 & 15.39 & 0.3216 & 63.20 & 805.25 \\
GameFactory & 14.66 & 11.25 & 0.5530 & 84.69 & 1223.60 & 15.04 & 11.37 & \textbf{0.5670} & 68.60 & 882.20 & \textbf{17.13} & \textbf{0.2950} & 51.82 & \textbf{706.70} \\
\midrule
\ours{} & \textbf{14.44} & \textbf{11.98} & \textbf{0.5356} & \textbf{81.84} & \textbf{1063.38} & \textbf{12.78} & \textbf{11.79} & 0.5713 & \textbf{62.52} & \textbf{861.18}  & 16.62 & 0.2987 & \textbf{49.90} & 710.57 \\
\ours{} w/o Fix & 15.20 & 11.14 & 0.5666 & 91.76 & 1283.63 & 13.83 & 11.34 & 0.5866 & 72.75 & 1044.59  & 14.65 & 0.3431 & 67.55 & 867.84 \\
\bottomrule
\end{tabular}
}
\vspace{-0.8ex}
\end{table*}

\FloatBarrier

\subsection{Ablation Study}
\label{sec:ablation_study}

\paragraph{Effect of aligning with the pretrained text space.}
To test whether alignment with the pretrained text space matters beyond merely
sharing a latent space, we compare against \ours{} w/o Text-Align, which routes
action tokens through a parameter-matched cross-attention over a randomly
initialized latent instead of the pretrained text-conditioning pathway. Cam
degrades from 26.99 to 29.60 on keyboard+camera
(Table~\ref{tab:cross_type_generalization}) and from 9.940 to 14.023 on
arm+camera (Table~\ref{tab:arm_camera_generalization}), while EE-TrajErr rises
from 19.6\% to 24.4\%, with FID and FVD on arm+camera staying close
(74.57/666.52 vs.\ 74.08/660.10). There, the drop is on control adherence,
not visual quality: alignment with the pretrained text space, not a shared
latent alone, drives the gains.

\paragraph{Effect of preserving the pretrained text-space interface.}
Keeping Fused-Text Cross-Attention fixed lets action conditioning enter
through the pretrained text-space interface. This ablation tests whether the
pretrained interface should remain a stable conditioning pathway or adapt
together with the new action modules. \ours{} w/o Fix updates this
interface: it lowers FVD on keyboard+camera (720.84 vs.\ 781.96,
Table~\ref{tab:cross_type_generalization}) but worsens every metric on the
per-subset tables (Tables~\ref{tab:subset_compare_results},~\ref{tab:wan_subset_results});
for example, SpatialVID FVD rises from 576.28 to 899.14 on the internal
backbone, so we keep it frozen.

\paragraph{Effect of not-provided placeholders.}
The ``not provided'' placeholder gives each absent action slot an explicit
state in the shared interface. Removing it degrades every metric in
Table~\ref{tab:cross_type_generalization}, raising Cam from 26.99 to 28.85 and
FID from 84.74 to 91.42, so representing unavailable action types explicitly
beats leaving them implicit.

\FloatBarrier
\vspace{-0.8ex}
\subsection{Interface Semantic Alignment Analysis}
\label{sec:interface_interpretability}
\vspace{-0.6ex}

\begin{figure*}[!t]
\centering
\includegraphics[width=0.54\textwidth,trim=8bp 9bp 6bp 7bp,clip]{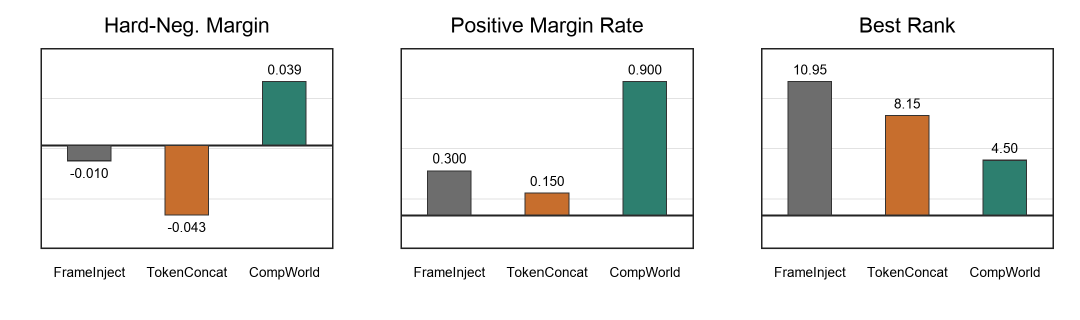}
\vspace{-1.0ex}
\caption{\textbf{Interface semantic alignment analysis.} Bars report semantic
text-pooling metrics; \ours{} yields positive margins and a lower best rank,
while FrameInject and TokenConcat sit at negative or near-zero margins.}
\label{fig:interface_interpretability}
\end{figure*}

\begin{wraptable}[7]{r}{0.53\columnwidth}
  \vspace{-3.2ex}
  \centering
  \caption{\textbf{Action-effect interface comparison.}}
  \label{tab:interface_interpretability}
  \scriptsize
  \setlength{\tabcolsep}{3pt}
  \renewcommand{\arraystretch}{0.92}
  \resizebox{\linewidth}{!}{
  \begin{tabular}{lccccc}
  \toprule
  Method & Top-3$\uparrow$ & Best Rank$\downarrow$ & Hard-Neg.$\uparrow$ & Pos.$\uparrow$ & CF Gain$\uparrow$ \\
  \midrule
  FrameInject & 0.200 & 10.95 & -0.0096 & 0.300 & -0.0152 \\
  TokenConcat & 0.200 & 8.15 & -0.0428 & 0.150 & -0.0112 \\
  \ours{} & \textbf{0.550} & \textbf{4.50} & \textbf{0.0391} & \textbf{0.900} & \textbf{0.0106} \\
  \bottomrule
  \end{tabular}
  }
  \vspace{-1.2ex}
\end{wraptable}

We further probe whether the action effect consumed by the denoising backbone is
semantically aligned with the text-conditioning interface, comparing the three
conditioning interfaces that share our action tokens
(Sec.~\ref{sec:exp_settings}). The probe diagnoses semantic accessibility in
each method's native consumed interface rather than serving as an extra
action-following metric: it asks whether pretrained text anchors rank the
intended action effect above confusable alternatives. On the keyboard and camera-pose
cases from Sec.~\ref{sec:cross_type_control_generalization}, we evaluate
text-anchor retrieval and counterfactual sensitivity across interfaces
(protocol in Appendix~\ref{app:interface_interpretability}).
Fig.~\ref{fig:interface_interpretability} and
Table~\ref{tab:interface_interpretability} show that \ours{} achieves higher
Top-3 retrieval, a lower best-anchor rank, and positive hard-negative margins
and CF Gain.

\vspace{-0.8ex}
\section{Conclusion}
\vspace{-0.4ex}
\vspace{-1.2ex}

We presented \ours{}, which projects heterogeneous action streams into a
text-aligned unified action space using the pretrained text space as a
shared interface prior, so keyboard, mouse, camera-pose, and robot-arm
controls can be composed at inference without paired training supervision for the composed pair.
\ours{} improves
compositional action control on both compositional benchmarks, action
following and video quality on separate action-type subsets across two
backbones, and yields a
more semantically aligned conditioning interface. These results position the
pretrained text space as an interface prior for compositional action
control, beyond conventional language prompts.

\paragraph{Limitations and broader impact.}
\ours{} reduces the need for paired multi-action supervision, though global single-agent conditioning and the temporal compression of the pretrained backbone still limit fine-grained high-frequency control and multi-entity composition. On arm+camera, RT-1 lacks an executable simulator, so our metrics measure camera and 2D end-effector trajectory consistency rather than task success. Controllable video world models can benefit simulation and robotics research, while carrying misuse risks in deceptive interactive media.

\newpage
\subsection*{AI use statement}

In this work, we used generative AI tools to edit the paper for readability. We
have not used generative AI tools for any task with required disclosure, such as
proposing hypotheses, designing or implementing methods and experiments, or
interpreting results, and the remaining required-disclosure tasks, such as
writing proofs, are not applicable to this work. We have reviewed all
AI-assisted work: every edited passage was checked by the authors. We take
responsibility for the final content of this work, including text, claims or
artifacts produced with the aid of generative AI.

\subsection*{Reproducibility statement}

To support reproducibility across public models and datasets, we evaluate \ours{} and all baselines not only on an internal 1B model but also on the open-weight Wan2.1-1.3B checkpoint \citep{wan} (Table~\ref{tab:wan_subset_results} and Appendix~\ref{app:overall_results}) over publicly available datasets (P2P, SpatialVID, and RT-1). The model formulation, training algorithm, and implementation settings are provided in Sec.~\ref{sec:action_tokens}--\ref{sec:action_to_text_fusion}, Sec.~\ref{sec:exp_settings}, and Appendices~\ref{app:training_algorithm}--\ref{app:dataset_details}.

\subsubsection*{Acknowledgments}

This work is supported by the Research Grant Council of Hong Kong through Early Career Scheme under grant 27214925 and NSFC-RGC Joint Research Scheme under grant N\_HKU769/25, and by the National Nature Science Foundation of China (No.\ 62402406).

\bibliographystyle{iclr2027_conference}
\bibliography{references}

\newpage
\appendix
\section{Training Algorithm}
\label{app:training_algorithm}

Algorithm~\ref{alg:training} summarizes how training videos annotated with only
a subset of supported action types are completed into fixed action slots before
entering the shared text-space interface.

\begin{algorithm}[H]
\caption{Training with Disjoint Action Sets and Placeholder Completion}
\label{alg:training}
\small
\KwIn{Dataset $\mathcal{D}$ of videos, prompts, heterogeneous action annotations and action-window length $w$;\\
\hspace{1.55cm} action type set $\mathcal{M}$; learnable placeholder embedding $\mathbf{u}^{\text{miss}}_m$ for each $m \in \mathcal{M}$}
\While{not converged}{
    Sample $(\mathbf{X}, c, \{\mathbf{A}_m\}_{m \in \mathcal{S}})$ from $\mathcal{D}$\;

    Encode video and text:
    $\mathbf{Z}_0 \leftarrow \mathcal{E}_v(\mathbf{X})$,
    $\mathbf{Y} \leftarrow \mathcal{E}_{\text{text}}(c)$\;

    \ForEach{$m \in \mathcal{M}$}{
        \eIf{$m \in \mathcal{S}$}{
            Align and encode $\mathbf{A}_m$:
            $\mathbf{U}_m \leftarrow \mathcal{E}_{a,m}(\mathbf{A}_m)$\;
        }{
            Use placeholder tokens:
            $\mathbf{U}_m \leftarrow
            \operatorname{Repeat}(\mathbf{u}^{\text{miss}}_m,n+1,w)$\;
        }
    }

    For each latent timestep $\tau$, concatenate action tokens in fixed slot order:
    $\mathbf{U}_{\tau} \leftarrow
    \operatorname{Concat}_{m\in\mathcal{M}}(\mathbf{U}_{m,\tau})$\;

    Fuse actions into the pretrained text-space interface:
    $\mathbf{Y}^{\mathrm{fuse}}_{\tau} \leftarrow
    \mathrm{CrossAttn}_{\mathrm{A2T}}(\mathbf{Y},\mathbf{U}_{\tau},\mathbf{U}_{\tau})+\mathbf{Y}$ for each $\tau$\;

    Sample $t \sim \mathcal{U}(1,T)$ and $\epsilon \sim \mathcal{N}(0,\mathbf{I})$, then obtain $\mathbf{Z}_{t}$\;

    Optimize the denoiser using Fused-Text Cross-Attention with
    $\{\mathbf{Y}^{\mathrm{fuse}}_{\tau}\}_{\tau=0}^{n}$:\\
    $\displaystyle
    \mathcal{L} =
    \left\|\epsilon_{\theta}(\mathbf{Z}_{t}, t,
    \{\mathbf{Y}^{\mathrm{fuse}}_{\tau}\}_{\tau=0}^{n}) - \epsilon
    \right\|_2^2$\;
}
\end{algorithm}

\section{Implementation Details}
\label{app:implementation_details}

\paragraph{Action encoders.}
Each action type produces a token sequence
\(\mathbf{U}_m \in \mathbb{R}^{(n+1) \times w \times d}\), matching the
notation in Sec.~\ref{sec:action_tokens}. For latent timestep \(\tau\), the
encoder consumes the local raw-action window aligned to the corresponding video
interval and maps it to \(w\) tokens of dimension \(d\): discrete keyboard
states are represented as multi-hot vectors, while continuous mouse,
camera-pose, and robot-arm inputs are projected from their raw action vectors by
type-specific MLP heads. When action type \(m\) is absent, its slot repeats the
learned placeholder \(\mathbf{u}^{\text{miss}}_m\) across all \((n+1)\times w\)
positions.

\paragraph{FrameInject broadcasting.}
FrameInject uses the same temporally aligned action tokens and placeholders as
\ours{}, but injects them into the visual stream rather than fusing them into
text tokens. Let \(\mathbf{H}^{(\ell)}_{\tau,s}\) denote the visual token at
latent timestep \(\tau\) and spatial index \(s\). For each \(\tau\), FrameInject
applies a layer-specific projection \(P_\ell\) to the concatenated slot tokens,
\(\mathbf{b}^{(\ell)}_{\tau} = P_\ell(\operatorname{Concat}_{m\in\mathcal{M}}\mathbf{U}_{m,\tau})\),
and broadcasts \(\mathbf{b}^{(\ell)}_{\tau}\) across the spatial tokens of that
latent timestep:
\(\tilde{\mathbf{H}}^{(\ell)}_{\tau,s} = \mathbf{H}^{(\ell)}_{\tau,s} + \mathbf{b}^{(\ell)}_{\tau}\).

\paragraph{Wan2.1-1.3B setting.}
The comparisons in Table~\ref{tab:wan_subset_results} and
Appendix~\ref{app:overall_results} keep the spatial resolutions and first-frame
conditioning of Sec.~\ref{sec:exp_settings} while following the native 81-frame
clip length of Wan2.1-1.3B (21 latent timesteps). All methods are trained with
AdamW at a constant learning rate of \(2\times10^{-5}\) and a per-GPU batch size
of 1 across 8 GPUs for 10{,}000 steps, and evaluated with classifier-free
guidance scale 5.0 and 50 sampling steps.

\section{Dataset Details}
\label{app:dataset_details}

Below we briefly summarize the data sources used across our compositional and
per-subset evaluations. In both cross-type compositional benchmarks
(Sec.~\ref{sec:cross_type_control_generalization}), the evaluated action pairs
never co-occur during training.

\paragraph{GameFactory / GF-Minecraft.}
GameFactory \citep{gamefactory} provides Minecraft gameplay videos with
keyboard and mouse annotations, including movement keys, control states, and
mouse pitch/yaw changes. We use GF-Minecraft as the keyboard-control training
source in Table~\ref{tab:cross_type_generalization} and for the held-out
key-combination analysis in Appendix~\ref{app:held_out_combinations}.

\paragraph{Context-as-Memory.}
Context-as-Memory \citep{yu2025context} provides long scene-consistent
navigation videos annotated with per-frame camera poses. In
Table~\ref{tab:cross_type_generalization}, it serves as the camera-pose training
source, while evaluation is performed on held-out GF-Minecraft clips whose mouse
rotations are converted into camera-pose commands.

\paragraph{P2P.}
Pixels2Play (P2P) \citep{yue2026scaling} contains 3D gameplay videos with
frame-aligned keyboard and mouse annotations. We use 8 games from P2P as the
keyboard-and-mouse subset in our multi-domain evaluation.

\paragraph{SpatialVID.}
SpatialVID \citep{wang2025spatialvid} is an in-the-wild video dataset annotated
with camera extrinsics and structured captions; we use its high-quality subset
(SpatialVID-HQ) as the camera-pose source in Tables~\ref{tab:arm_camera_generalization}--\ref{tab:wan_subset_results}.

\paragraph{RT-1.}
RT-1 \citep{rt-1} is a real-world tabletop manipulation dataset providing
language instructions and 7-D robot-arm and gripper actions, serving as an
embodied control domain distinct from gameplay and camera navigation.

\section{Merged Quantitative Results}
\label{app:overall_results}

Table~\ref{tab:overall_results} reports the aggregate evaluation across the
held-out test splits of P2P, SpatialVID, and RT-1 on both the internal 1B
backbone and Wan2.1-1.3B. \ours{} achieves the best aggregate performance across
all five metrics on both generators.

\begin{table}[!ht]
\centering
\caption{Merged evaluation on the internal 1B model and Wan2.1-1.3B across P2P, SpatialVID, and RT-1.}
\label{tab:overall_results}
\small
\setlength{\tabcolsep}{5pt}
\begin{tabular}{llccccc}
\toprule
Backbone & Method & Cam$\downarrow$ & PSNR$\uparrow$ & LPIPS$\downarrow$ & FID$\downarrow$ & FVD$\downarrow$ \\
\midrule
\multicolumn{7}{l}{\emph{Internal 1B}} \\
& FrameInject & 18.41 & 13.56 & 0.4890 & 51.79 & 529.04 \\
& TokenConcat & 11.24 & 15.06 & 0.4409 & 41.48 & 370.28 \\
& GameFactory & 12.54 & 14.93 & 0.4460 & 46.01 & 447.40 \\
& \ours{} & \textbf{9.69} & \textbf{16.09} & \textbf{0.4112} & \textbf{39.61} & \textbf{363.00} \\
& \ours{} w/o Fix & 10.35 & 14.88 & 0.4406 & 48.08 & 471.48 \\
\midrule
\multicolumn{7}{l}{\emph{Wan2.1-1.3B}} \\
& FrameInject & 14.50 & 11.43 & 0.5526 & 66.37 & 739.15 \\
& TokenConcat & 13.95 & 12.68 & 0.4901 & 51.87 & 612.16 \\
& GameFactory & 14.87 & 13.25 & 0.4717 & 48.10 & 531.00 \\
& \ours{} & \textbf{13.37} & \textbf{13.47} & \textbf{0.4685} & \textbf{44.88} & \textbf{485.32} \\
& \ours{} w/o Fix & 14.39 & 12.38 & 0.4988 & 54.64 & 642.20 \\
\bottomrule
\end{tabular}
\end{table}

\section{Held-Out Action Combinations}
\label{app:held_out_combinations}

As a complementary within-modality test, we evaluate generalization to held-out
joint keyboard commands on GF-Minecraft \citep{gamefactory} under two video-level
splits: (a) holding out Forward+Left videos while retaining other WASD pairs
(Forward+Right, Backward+Left, Backward+Right), and (b) filtering out all
sustained pairwise WASD combinations from training. Table~\ref{tab:unseen_action_combinations}
shows that \ours{} outperforms FrameInject and TokenConcat on all metrics across
both splits.

\begin{table}[!ht]
\centering
\caption{Held-out action combination generalization on GF-Minecraft.}
\label{tab:unseen_action_combinations}
\small
\setlength{\tabcolsep}{4pt}
\begin{tabular}{@{}c@{\hspace{0.03\textwidth}}c@{}}
\begin{minipage}[t]{0.46\textwidth}
\centering
\textbf{(a) Similar WASD Pairs Observed}\\[-1pt]
\resizebox{\linewidth}{!}{
\begin{tabular}{lccccc}
\toprule
Method & Cam$\downarrow$ & PSNR$\uparrow$ & LPIPS$\downarrow$ & FID$\downarrow$ & FVD$\downarrow$ \\
\midrule
FrameInject & 10.12 & 19.79 & 0.4467 & 42.43 & 494.98 \\
TokenConcat & 10.24 & 20.00 & 0.4462 & 42.56 & 456.70 \\
\midrule
\ours{} & \textbf{10.05} & \textbf{20.04} & \textbf{0.4433} & \textbf{39.68} & \textbf{440.93} \\
\bottomrule
\end{tabular}
}
\end{minipage}
&
\begin{minipage}[t]{0.46\textwidth}
\centering
\textbf{(b) All WASD Pairs Filtered}\\[-1pt]
\resizebox{\linewidth}{!}{
\begin{tabular}{lccccc}
\toprule
Method & Cam$\downarrow$ & PSNR$\uparrow$ & LPIPS$\downarrow$ & FID$\downarrow$ & FVD$\downarrow$ \\
\midrule
FrameInject & 11.73 & 19.55 & 0.4520  & 46.62 & 533.62\\
TokenConcat & 11.22 & 19.49 &  0.4553 & 44.39 & 516.72 \\
\midrule
\ours{} & \textbf{10.96} & \textbf{19.61} & \textbf{0.4478} & \textbf{43.62} & \textbf{454.57} \\
\bottomrule
\end{tabular}
}
\end{minipage}
\end{tabular}
\end{table}

\FloatBarrier
\section{Interface Semantic Alignment Details}
\label{app:interface_interpretability}

\begin{figure}[!ht]
\centering
\includegraphics[width=0.76\linewidth]{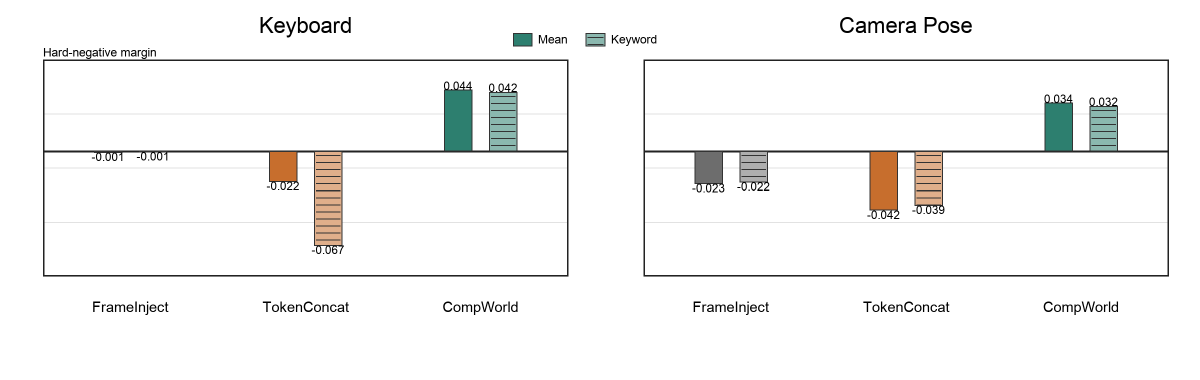}
\caption{Action-effect retrieval breakdown by action type. \ours{} achieves
positive hard-negative margins for both keyboard and camera-pose actions under
mean and keyword-span pooling.}
\label{fig:interface_retrieval_breakdown}
\end{figure}

To evaluate semantic accessibility in Sec.~\ref{sec:interface_interpretability}
without training an auxiliary projector, we measure each action's pooled effect
relative to an idle input \(a_0\) directly in each method's consumed interface:
\(\Delta_{\mathrm{\ours{}}}(c,a) = \operatorname{Pool}(F(c,a) - T(c))\) for
\ours{} (fused minus base text tokens),
\(\Delta_{\mathrm{TokenConcat}}(a) = \operatorname{Pool}(K(a) - K(a_0))\) for
TokenConcat (appended action-token keys), and
\(\Delta_{\mathrm{FrameInject}}(a) = \operatorname{Pool}(G(a) - G(a_0))\) for
FrameInject (visual-side action shift). For each canonical keyboard and
camera-pose action case, we embed short positive, confusable hard-negative, and
unrelated motion text anchors with the backbone text encoder and rank them by
cosine similarity to the measured shift, reporting Top-3 hit rate, best positive
rank (Best Rank), Hard-Negative Margin (best positive minus strongest
hard-negative similarity), Positive Margin Rate (Pos., fraction of cases with
positive margin), and counterfactual margin gain under swapped opposite actions
(CF Gain). Fig.~\ref{fig:interface_retrieval_breakdown} shows the action-type
breakdown across mean and keyword-span pooling.

\end{document}